\documentclass[letterpaper,10pt,conference]{ieeeconf}
\IEEEoverridecommandlockouts
\usepackage[T1]{fontenc}
\usepackage{times,amsmath,amssymb,graphicx,booktabs,cite,algorithm,algorithmic}
\usepackage[hidelinks]{hyperref}
\hypersetup{pdftitle={Sampling-Based Motion Replanning for End-to-End Autonomous Driving},pdfauthor={Yuhong Jiang, Junzhi Zhang, Shijie Zhao, Xinhan Li, Chengkun He, and Ruihai Ma}}
\newcommand{\clip}{\operatorname{clip}}
\begin{document}
\title{Sampling-Based Motion Replanning for End-to-End Autonomous Driving}
\author{Yuhong Jiang$^{a}$, Junzhi Zhang$^{a,b,*}$, Shijie Zhao$^{b}$, Xinhan Li$^{a}$, Chengkun He$^{a,b}$, and Ruihai Ma$^{a,b}$\\[4pt]
{\small $^{a}$School of Vehicle and Mobility, Tsinghua University, Beijing, China}\\
{\small $^{b}$State Key Laboratory of Intelligent Green Vehicle and Mobility, Tsinghua University, Beijing, China}%
\thanks{$^{*}$Corresponding author.}}
\maketitle
\thispagestyle{empty}\pagestyle{empty}

\begin{abstract}
End-to-end autonomous driving planners predict future ego trajectories directly from onboard sensor inputs, either by regressing a single trajectory or selecting from a finite set of candidates in a single forward pass.
However, the resulting trajectories may still benefit from local refinement in continuous motion space before execution.
This paper introduces a training-free, sampling-based motion replanning framework that treats the predicted trajectory as a warm start for iterative Model Predictive Path Integral (MPPI) optimization in continuous vehicle control space.
The replanner draws temporally correlated, symmetric perturbations in longitudinal acceleration and front steering angle, propagates them in parallel through a kinematic bicycle model, and evaluates candidates in batches using a frozen neural scorer with cached scene features.
The trajectories generated by successive MPPI updates are retained and jointly evaluated alongside the initial trajectory for final selection.
Evaluated on all 12,146 NAVSIM-v1 \texttt{navtest} scenes, the proposed replanner consistently improves all twelve tested planners without retraining, raising DrivoR PDMS from 94.65 to 95.27.
These results demonstrate its potential as a lightweight post-processing module for real-time autonomous driving.
\end{abstract}

\section{Introduction}
End-to-end learning has emerged as a dominant paradigm in autonomous driving, unifying perception and planning to predict future ego motion directly from onboard sensor streams and navigation commands~\cite{tf,navsim,diffusion,drivor}.
Alongside models that regress a single trajectory~\cite{tf,navsim}, architectures such as DiffusionDrive~\cite{diffusion} and DrivoR~\cite{drivor} generate multiple candidate trajectories and use a learned scorer to select the best trajectory, achieving strong empirical results.

In architectures that separate proposal generation from scoring, final planning quality depends heavily on both components: the generator must produce diverse, feasible motions, and the scorer must accurately rank them.
Even with a capable learned scorer, however, obtaining high-quality candidate trajectories remains challenging.
Existing end-to-end planners typically produce either a single trajectory or a finite set of candidates in a single forward pass, leaving the surrounding continuous trajectory space largely unexplored.
This motivates local motion replanning before trajectory tracking, where the key challenge lies in efficiently exploring physically feasible alternatives under limited computational budgets.

Sampling-based trajectory optimization addresses this challenge by exploring and selecting candidate motions in parallel.
Rather than relying solely on offline training to cover all local refinements, sampling-based methods evaluate alternatives directly during planning.
They require no gradient backpropagation through complex neural scorers and naturally handle multi-objective driving costs.
Representative approaches include the cross-entropy method (CEM)~\cite{cem}, which iteratively refits a sampling distribution to elite samples, and model predictive path integral (MPPI) control~\cite{itmpc}, which updates a nominal control sequence using a weighted average over all sampled rollouts.

\begin{figure*}[!t]
\centering
\includegraphics[width=\textwidth]{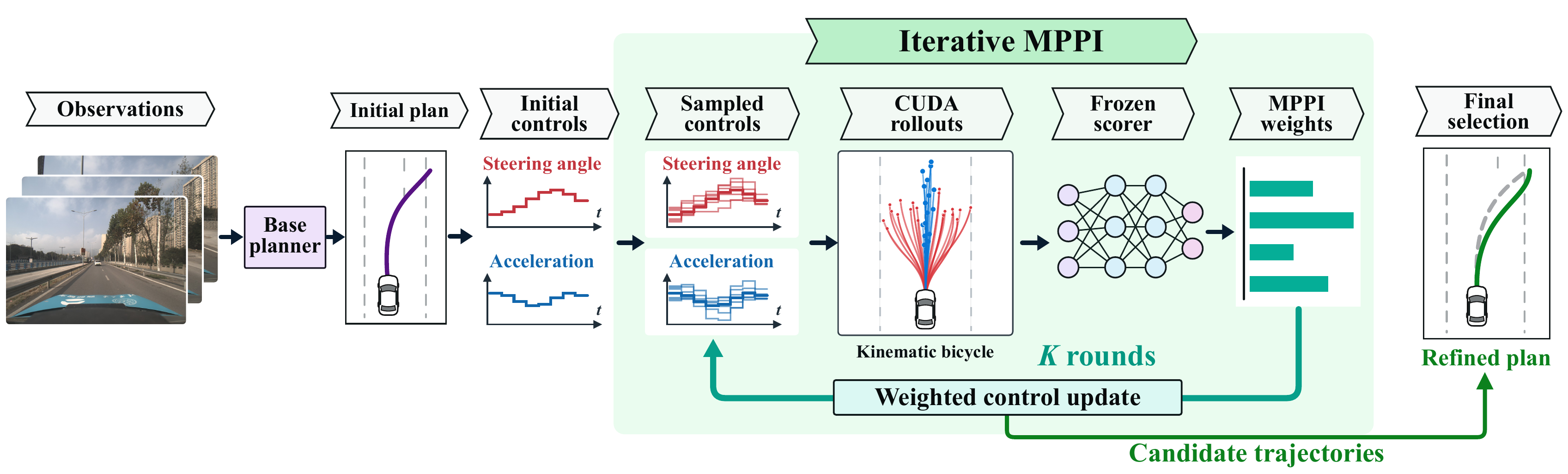}
\caption{\textbf{Overview of the iterative MPPI replanner.} Given an initial trajectory from the base planner, the replanner extracts a nominal sequence of accelerations and front steering angles. In each MPPI round, control perturbations are sampled in parallel, propagated through a kinematic bicycle model, and evaluated by a frozen trajectory scorer using cached visual features. After $K$ rounds, the weighted trajectory updates retained across rounds are compared with the original trajectory to select the final output.}
\label{fig:overview}
\end{figure*}

Building on these advantages, this paper presents an iterative MPPI motion replanning framework without retraining, as illustrated in Fig.~\ref{fig:overview}.
Starting from accelerations and front steering angles extracted from the base planner's trajectory, the replanner samples smooth, paired symmetric control perturbations and rolls them out in parallel through a kinematic bicycle model so that candidate motions respect geometric curvature limits.
At each round, MPPI updates the controls by weighting all rollouts with a frozen scorer using cached visual features, retaining each round's weighted trajectory update to consistently improve planning quality with low computational overhead.

The main contributions of this work are summarized as follows:
\begin{itemize}
\item \textbf{Kinematically constrained motion replanning.} The proposed replanner jointly optimizes longitudinal acceleration and front-wheel steering angle in a kinematic bicycle model that enforces curvature bounds by construction.
\item \textbf{Efficient iterative MPPI optimization.} The replanner combines temporally correlated, symmetric sampling with cross-round candidate selection to refine trajectories under a limited sampling budget.
GPU-parallel rollouts and batched neural scoring with cached scene features enable millisecond-level optimization.
\item \textbf{Cross-planner transfer without retraining.} The proposed replanner generalizes across twelve diverse planners on NAVSIM-v1 using a single frozen scorer, achieving consistent improvements over both the original planners and the CEM baseline.
\end{itemize}

\section{Related Work}
\subsection{End-to-End Trajectory Planning and Learned Scoring}
End-to-end autonomous driving planners predict future ego trajectories directly from multimodal sensor observations.
Representative single-trajectory and generative pipelines include TransFuser~\cite{tf,navsim}, Latent TransFuser (LTF), UniAD~\cite{uniad}, VAD~\cite{vad}, GenAD~\cite{genad}, and SparseDrive~\cite{sparsedrive}, which unify perception, prediction, and planning in a single learned network.
To better handle multimodal driving decisions, recent methods generate multiple trajectory proposals and select among them using a learned scorer, including vocabulary-based planners such as Hydra-MDP~\cite{hydramdp}, rule-informed scoring baselines such as PDM~\cite{pdm}, diffusion planners such as DiffusionDrive~\cite{diffusion}, and decoupled architectures such as DrivoR~\cite{drivor}.

Other recent works improve trajectory evaluation by designing better training sample distributions~\cite{samples}, training lightweight verifiers~\cite{drivever}, or gating candidate updates via agreement across multiple scorers~\cite{tto}.
The proposed replanner reuses a single frozen scoring decoder without retraining to guide local motion replanning around any base planner's trajectory.

\subsection{Sampling-Based Trajectory Optimization and Replanning}
Sampling-based trajectory optimization has been widely studied in robotics and autonomous driving.
Gradient-free samplers such as the cross-entropy method (CEM)~\cite{cem} and model predictive path integral (MPPI) control~\cite{itmpc} sample candidate control sequences, evaluate their costs, and iteratively shift the sampling distribution toward lower-cost regions.
Whereas classical controllers rely on hand-crafted costs, recent MPPI extensions improve trajectory smoothness, covariance design, and multimodal exploration through smooth perturbation spaces~\cite{smooth}, low-pass filtering~\cite{lowpass}, optimal sampling covariances~\cite{covo}, and Stein variational guided updates~\cite{svgmppi}.

In end-to-end driving, replanning offers a direct way to refine predicted trajectories before execution.
Most closely related to the proposed approach, TOAD~\cite{toad} treats a frozen trajectory scorer as a reward function and optimizes longitudinal acceleration and yaw rate sequences with CEM.
The proposed replanner follows this replanning paradigm, using iterative MPPI over all sampled rollouts in acceleration and front steering angle space, retaining each round's weighted trajectory update, and combining parallel sampling and batched scoring with cached scene features for efficient online refinement.

\section{Sampling-Based Motion Replanning}
Given a reference trajectory $\tau_0$ from a base planner over $N_p$ steps with sampling period $T_s$, the measured initial state $x_0$, and a frozen learned scorer, the goal is to generate a kinematically feasible replanned trajectory $\tau^*$ that achieves a higher predicted driving score.
As illustrated in Fig.~\ref{fig:overview} and summarized in Algorithm~\ref{alg:mppi}, the replanner infers an initial control sequence from $\tau_0$ and iteratively refines it through $K$ rounds of parallel MPPI sampling, batched scorer evaluation, and trajectory selection.

\subsection{Kinematic Vehicle Model and Control Initialization}
The rear-axle state is $x=(X,Y,\psi,v)^\top$, the control input is $u=(a,\delta)^\top$, and $U=(u_0,\ldots,u_{N_p-1})$ denotes the control sequence over the horizon.
With wheelbase $L$, the kinematic bicycle model is
\begin{equation}
\dot x=
\begin{bmatrix}
 \dot X\\
 \dot Y\\
 \dot\psi\\
 \dot v
\end{bmatrix}
=
\begin{bmatrix}
 v\cos\psi\\
 v\sin\psi\\
 (v/L)\tan\delta\\
 a
\end{bmatrix},
\label{eq:kinematics}
\end{equation}
where the path curvature is $\kappa = \tan\delta / L$ and satisfies $|\kappa| \le \tan\delta_{\max} / L$ under steering bounds $|\delta| \le \delta_{\max}$.
Because heading change is coupled to travel distance via $d\psi = \kappa\,ds$, the vehicle cannot rotate in place when $v=0$.
Holding each control input constant over $T_s$, the replanner discretizes~\eqref{eq:kinematics} with midpoint heading integration and non-negative speed clamping.
The resulting forward rollout operator $\tau=\mathcal F(x_0,U)$ maps the initial state $x_0$ and control sequence $U$ to a trajectory, with $\clip(\cdot)$ bounding acceleration to $[a_{\min},a_{\max}]$ and steering angle to $[-\delta_{\max},\delta_{\max}]$ prior to rollout.

To initialize $U^0$ from $\tau_0$, reference speed $v$, acceleration $a$, and clipped yaw rate $r\in[-r_{\max},r_{\max}]$ are estimated from successive waypoints.
With $v$ floored at $v_{\min}$, inverting~\eqref{eq:kinematics} yields the initial steering angle
\begin{equation}
 \delta=\arctan\!\left(\frac{Lr}{v}\right).
\label{eq:scale}
\end{equation}
Forward rollouts always use the propagated speed without this initialization floor.

\begin{algorithm}[t]
\caption{Parallel MPPI Motion Replanning}
\label{alg:mppi}
\footnotesize
\begin{algorithmic}[1]
\REQUIRE Reference $\tau_0$, state $x_0$, initial sequence $U^0$, sample count $N$, rounds $K$, cached scene features
\STATE Initialize candidate set $\mathcal C\gets\{\tau_0\}$
\FOR{$j=0$ \textbf{to} $K-1$}
  \STATE Sample paired AR(1) perturbations $\pm\Delta U_i$ via~\eqref{eq:ar1}
  \STATE Simulate $\tau_i=\mathcal F(x_0,\clip(U^j+\Delta U_i))$ in parallel via~\eqref{eq:kinematics}
  \STATE Score trajectories and compute $J_i=S(\tau_0)-S(\tau_i)$
  \STATE Compute weights $w_i=\operatorname{softmax}(-J_i/T)$
  \STATE Update $U^{j+1}=U^j+\sum_i w_i\Delta U_i$
  \STATE Roll out $\hat\tau^{j+1}=\mathcal F(x_0,\clip(U^{j+1}))$ and add it to $\mathcal C$
\ENDFOR
\STATE Re-evaluate $\mathcal C$ together and select $\tau^{*}=\arg\min_{\tau\in\mathcal C} J(\tau)$
\STATE \textbf{return} $\tau^{*}$, preferring $\tau_0$ on ties
\end{algorithmic}
\end{algorithm}

\subsection{Iterative MPPI Replanning}
The $K$ optimization rounds are indexed by $j$, with $N$ samples indexed by $i$ in each round.
Independent perturbations across time steps can cause abrupt changes in acceleration and steering angle.
To explore temporally coherent control sequences, standardized noise is generated via a first-order autoregressive process with correlation $\rho\in[0,1)$ and scaled by $(\sigma_a,\sigma_\delta)$:
\begin{equation}
\begin{aligned}
 z_k &= \rho\,z_{k-1} + \sqrt{1-\rho^2}\,\xi_k, \qquad \xi_k \sim \mathcal N(0,I),\\
 \Delta u_k &= \operatorname{diag}(\sigma_a,\sigma_\delta)\,z_k,
\end{aligned}
\label{eq:ar1}
\end{equation}
starting from $z_0=\xi_0$, forming a perturbation sequence $\Delta U_i=(\Delta u_0,\ldots,\Delta u_{N_p-1})$ whose acceleration and steering channels are independent.
To explore both directions around $U^j$ under a limited sampling budget, the replanner draws $N/2$ such perturbations and pairs each with its negative to generate candidate trajectories:
\begin{equation}
\begin{aligned}
 \Delta U_{i+N/2}&=-\Delta U_i,\quad i=1,\ldots,N/2,\\
 \tau_i&=\mathcal F(x_0,\clip(U^j+\Delta U_i)).
\end{aligned}
\label{eq:sample}
\end{equation}

Trajectory evaluation uses the pretrained scoring module of DrivoR~\cite{drivor}, which imitates the NAVSIM PDM score~\cite{navsim} through separate prediction heads for no at-fault collision (NC), drivable-area compliance (DAC), time to collision (TTC), ego progress (EP), and comfort (C).
Writing $p_h$ for the predicted score of head $h$ on trajectory $\tau$, the predicted log score is
\begin{equation}
 S(\tau)=\log\!\left[p_{\rm NC}p_{\rm DAC}
 (5p_{\rm TTC}+5p_{\rm EP}+2p_{\rm C})\right].
 \label{eq:logscore}
\end{equation}
Because the scoring decoder applies attention across candidates, $\tau_i$ and $\tau_0$ are evaluated together in the same candidate batch.
The optimization minimizes the cost relative to the reference trajectory,
\begin{equation}
 J_i = S(\tau_0)-S(\tau_i).
\label{eq:reward}
\end{equation}
The reference trajectory has zero cost, and a revision achieves negative cost whenever it improves the predicted score.

At temperature $T>0$, MPPI~\cite{itmpc} assigns higher exponential weights to lower-cost rollouts and updates the nominal control sequence:
\begin{equation}
\begin{aligned}
 w_i&=\frac{\exp(-J_i/T)}{\sum_{n=1}^{N}\exp(-J_n/T)},\\
 U^{j+1}&=U^j+\sum_{i=1}^{N}w_i\Delta U_i .
\end{aligned}
\label{eq:update}
\end{equation}
Thus a single trajectory weight jointly updates acceleration and steering across the horizon, and for each symmetric pair $\pm\Delta U_i$ equal weights cancel automatically.

\subsection{Parallel Execution and Trajectory Selection}
To support multi-round search within tight real-time budgets, scene perception features are encoded once per frame and cached across all iterations.
Within each round, all $N$ kinematic rollouts execute in parallel via CUDA kernels, and the resulting trajectories are evaluated in batches by the lightweight scoring decoder alongside $\tau_0$ within the same candidate context, with MPPI weights normalized across all $N$ samples.

Because iterative updates are not guaranteed to improve monotonically across rounds and may overfit the learned scorer, each updated control sequence is rolled out into a candidate trajectory $\hat\tau^{j+1}=\mathcal F(x_0,\clip(U^{j+1}))$ and stored in the candidate pool $\mathcal C=\{\tau_0,\hat\tau^1,\ldots,\hat\tau^K\}$.
After $K$ rounds, all trajectories in $\mathcal C$ are re-evaluated together in a common candidate set and selected via
\begin{equation}
 \tau^{*} = \arg\min_{\tau\in\mathcal C} J(\tau).
\label{eq:select}
\end{equation}
Because $\tau_0\in\mathcal C$ has zero cost and is preferred on ties, the replanner accepts a revision only when it strictly lowers the cost, and otherwise retains $\tau_0$ (Algorithm~\ref{alg:mppi}).

\begin{table}[!b]
\centering
\caption{Vehicle model and MPPI parameters.}
\label{tab:params}
\footnotesize
\renewcommand{\arraystretch}{0.95}
\setlength{\aboverulesep}{1pt}
\setlength{\belowrulesep}{1pt}
\setlength{\tabcolsep}{3pt}
\begin{tabular*}{0.90\columnwidth}{@{\extracolsep{\fill}}ll@{}}
\toprule
Parameter & Value \\
\midrule
Prediction horizon $N_p$ & $8$ steps \\
Sampling period $T_s$ & $0.5$\,s \\
Wheelbase $L$ & $3.089$\,m \\
Minimum acceleration $a_{\min}$ & $-4$\,m/s$^2$ \\
Maximum acceleration $a_{\max}$ & $2.4$\,m/s$^2$ \\
Steering angle limit $\delta_{\max}$ & $0.5$\,rad \\
\addlinespace[2pt]
Yaw rate limit for initialization $r_{\max}$ & $0.5$\,rad/s \\
Speed floor for initialization $v_{\min}$ & $3$\,m/s \\
Acceleration noise std.\ $\sigma_a$ & $0.65$\,m/s$^2$ \\
Yaw rate noise std.\ $\sigma_r$ & $0.035$\,rad/s \\
Steering angle noise std.\ $\sigma_\delta$ & $L\sigma_r/\max(v,v_{\min})$ \\
\addlinespace[2pt]
Samples per iteration $N$ & $256$ \\
MPPI iterations $K$ & $3$ \\
Temporal correlation $\rho$ & $0.55$ \\
MPPI temperature $T$ & $0.016$ \\
\bottomrule
\end{tabular*}
\end{table}

\begin{table*}[!t]
\centering
\caption{PDMS comparison across twelve planners on NAVSIM-v1.}
\label{tab:planners}
\footnotesize
\setlength{\tabcolsep}{5pt}
\begin{tabular*}{0.80\textwidth}{@{\extracolsep{\fill}}lrrrr@{}}
\toprule
Planner & Initial & CEM & MPPI & Gain \\
\midrule
\multicolumn{5}{l}{\emph{Regression-based planners}} \\
TransFuser~\cite{tf} & 83.41 & $91.40\pm0.01$ & $\mathbf{92.11\pm0.09}$ & $+8.70$ \\
LTF~\cite{navsim} & 84.15 & $91.35\pm0.04$ & $\mathbf{92.04\pm0.12}$ & $+7.89$ \\
\midrule
\multicolumn{5}{l}{\emph{Generative (diffusion / flow-matching) planners}} \\
MeanFuser~\cite{meanfuser} & 89.03 & $92.13\pm0.02$ & $\mathbf{93.06\pm0.10}$ & $+4.03$ \\
GoalFlow~\cite{goalflow} & 90.13 & $92.13\pm0.07$ & $\mathbf{93.22\pm0.09}$ & $+3.09$ \\
DiffusionDrive~\cite{diffusion} & 90.41 & $92.19\pm0.04$ & $\mathbf{92.46\pm0.03}$ & $+2.05$ \\
ManeuverFlow~\cite{maneuverflow} & 90.51 & $92.59\pm0.01$ & $\mathbf{93.47\pm0.07}$ & $+2.96$ \\
\midrule
\multicolumn{5}{l}{\emph{Scoring- and rule-based planners}} \\
WoTE~\cite{wote} & 88.22 & $91.65\pm0.04$ & $\mathbf{92.55\pm0.06}$ & $+4.33$ \\
PDM-Closed~\cite{pdm} & 89.99 & $92.01\pm0.03$ & $\mathbf{92.66\pm0.15}$ & $+2.67$ \\
Hydra-MDP~\cite{hydramdp} & 90.84 & $92.34\pm0.02$ & $\mathbf{93.42\pm0.06}$ & $+2.58$ \\
iPad~\cite{ipad} & 91.79 & $93.44\pm0.01$ & $\mathbf{94.03\pm0.05}$ & $+2.24$ \\
RAP-DINO~\cite{rap} & 93.81 & $94.47\pm0.02$ & $\mathbf{94.73\pm0.02}$ & $+0.92$ \\
DrivoR~\cite{drivor} & 94.65 & $94.92\pm0.03$ & $\mathbf{95.27\pm0.02}$ & $+0.62$ \\
\bottomrule
\end{tabular*}
\end{table*}

\begin{figure*}[!t]
\centering
\includegraphics[width=.98\textwidth]{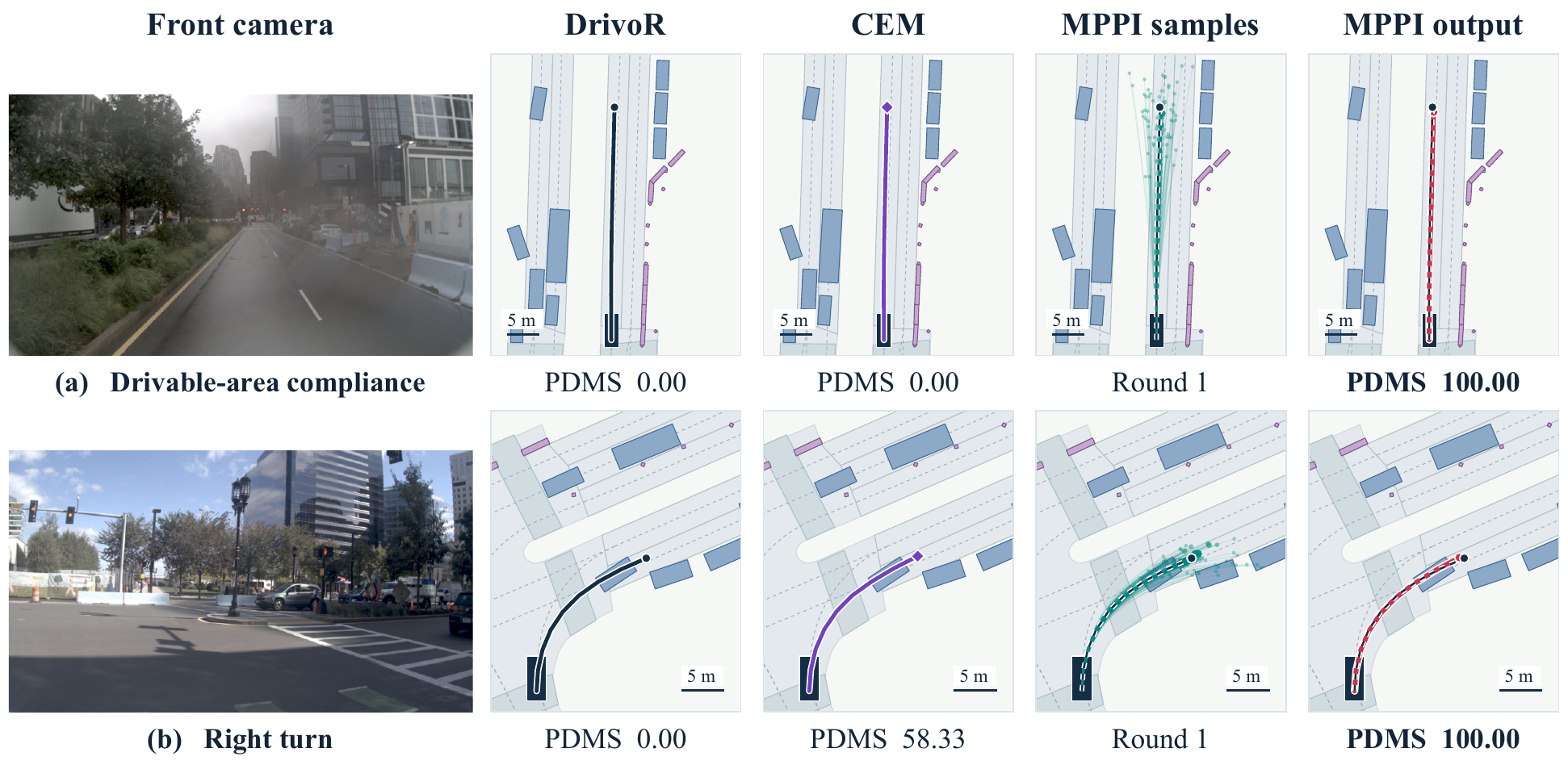}
\caption{Two representative DrivoR scenarios illustrating (a) drivable-area compliance and (b) a right turn. Darker curves indicate higher weights, and dots mark positions at 4\,s.}
\label{fig:motion}
\end{figure*}

\section{Experiments}
\subsection{Experimental Setup}
Table~\ref{tab:params} lists the default vehicle model and MPPI parameters.
The planning horizon is 4\,s with a sampling interval of 0.5\,s.
All experiments were conducted on an NVIDIA RTX 3090 GPU.

The evaluation covers all 12,146 scenes from 136 driving logs in the NAVSIM-v1 \texttt{navtest} split~\cite{navsim}.
Planning performance is evaluated using the Predictive Driver Model Score (PDMS).

The replanner was applied to twelve base planners without retraining.
The reference $\tau_0$ is either the single trajectory predicted by the planner or a trajectory selected from its proposals.
The CEM baseline reproduces TOAD~\cite{toad} using 64 samples per round over 10 iterations with its original trajectory acceptance rules.
Both methods start from the same reference trajectory and use the same frozen DrivoR~\cite{drivor} scorer, with multi-seed results reported as mean $\pm$ standard deviation.

\subsection{Main Results on NAVSIM-v1}
Table~\ref{tab:planners} summarizes the replanning performance across twelve planners on NAVSIM-v1.
With a single frozen trajectory scorer, the proposed replanner improves the mean PDMS of all evaluated planners without retraining, demonstrating strong transferability across diverse planning paradigms.
The improvements are particularly pronounced for regression-based planners such as TransFuser~\cite{tf} ($+8.70$) and LTF~\cite{navsim} ($+7.89$), which output a single trajectory and therefore lack alternative proposals for downstream selection.

The benefit of motion replanning also extends to generative and scoring-based planners.
Across the four diffusion and flow-matching planners, continuous control-space optimization adds $+2.05$ to $+4.03$ PDMS points.
In particular, for DiffusionDrive~\cite{diffusion}, selecting the highest-scoring trajectory among 20 proposals raises PDMS from 88.07 to 90.41, and subsequent MPPI refinement further raises the score to 92.46, illustrating the remaining potential for local refinement beyond discrete proposal selection.
Even for strong scoring- and rule-based planners such as PDM-Closed~\cite{pdm}, Hydra-MDP~\cite{hydramdp}, iPad~\cite{ipad}, RAP-DINO~\cite{rap}, and DrivoR~\cite{drivor}, local replanning consistently yields positive gains with low variance across random seeds.

Compared with the CEM baseline, MPPI achieves higher mean PDMS on all twelve evaluated planners.
Across Hydra-MDP~\cite{hydramdp}, iPad~\cite{ipad}, and RAP-DINO~\cite{rap}, the mean gain over CEM is 0.64 points, and on DrivoR~\cite{drivor}, MPPI improves the base planner's score by 0.62 points, reaching the highest overall PDMS of 95.27.
These results confirm that weighting all sampled rollouts in steering-angle control space exploits a limited sampling budget more effectively than elite-set refitting in CEM.
Fig.~\ref{fig:motion} illustrates two representative DrivoR revisions: in Fig.~\ref{fig:motion}(a), MPPI restores drivable-area compliance where both the initial trajectory and CEM fail; in the right turn of Fig.~\ref{fig:motion}(b), CEM resolves the collision but fails the TTC check, whereas the selected MPPI trajectory passes both checks and achieves a full score.

\subsection{Analysis of Replanning Design Choices}
The experiments on DrivoR examine how the choice of sampling space and the search-and-selection mechanism affect replanning performance.

\emph{Control Parameterization and Kinematic Feasibility.}
To evaluate the impact of sampling space, Table~\ref{tab:geometry} compares direct trajectory sampling $(X,Y,\psi)$, yaw-rate control $(a,r)$, and front steering-angle control $(a,\delta)$ on DrivoR under the same scorer and $256\times3$ rollout budget.
In addition to PDMS, the evaluation reports the curvature violation rate (CVR), defined as the percentage of accepted revisions containing at least one step violating
\begin{equation}
 |\Delta\psi_k| \le \frac{\tan\delta_{\max}}{L}\,d_k,
\label{eq:cvr}
\end{equation}
where $d_k=\sqrt{(X_{k+1}-X_k)^2+(Y_{k+1}-Y_k)^2}$ is the step displacement and $\Delta\psi_k$ is the wrapped heading change.

Direct trajectory perturbations ignore nonholonomic vehicle constraints, degrading PDMS to 94.35 with a 7.38\% CVR.
Yaw-rate control improves PDMS to 94.90, yet 6.91\% of its accepted revisions still violate the curvature bound because the admissible yaw rate $|r_k|\le v_k\tan\delta_{\max}/L$ depends on each rollout's speed profile.
By contrast, sampling front steering angle enforces $\kappa=\tan\delta/L$ uniformly through a single bound $|\delta_k|\le\delta_{\max}$, achieving both the highest PDMS (95.27) and 0.00\% CVR across all accepted revisions.

\begin{table}[!htb]
\centering
\caption{Comparison of different sampling spaces.}
\label{tab:geometry}
\footnotesize
\setlength{\tabcolsep}{2pt}
\renewcommand{\arraystretch}{1.12}
\begin{tabular*}{\columnwidth}{@{\extracolsep{\fill}}lcc@{}}
\toprule
Sampling space & PDMS $\uparrow$ & CVR (\%) $\downarrow$ \\
\midrule
Trajectory $(X,Y,\psi)$ & 94.35 & 7.38 \\
Control $(a,r)$ & 94.90 & 6.91 \\
Control $(a,\delta)$ & \textbf{95.27} & \textbf{0.00} \\
\bottomrule
\end{tabular*}
\end{table}

\emph{Multi-Round Trajectory Selection.}
Table~\ref{tab:rounds} summarizes the source of the final selected trajectory on DrivoR.
In 45.6\% of scenes, the replanner retains the original trajectory $\tau_0$, avoiding unnecessary changes when the base plan is already satisfactory.
Among accepted revisions, nearly half come from Rounds 1--2 rather than the final round, indicating that iterative updates do not improve monotonically and that pooling intermediate candidates is preferable to keeping only the last round.

\begin{table}[!htb]
\centering
\caption{Distribution of selected trajectory sources on DrivoR.}
\label{tab:rounds}
\footnotesize
\setlength{\tabcolsep}{4pt}
\begin{tabular*}{\columnwidth}{@{\extracolsep{\fill}}lcccc@{}}
\toprule
Source & Original $\tau_0$ & Round 1 & Round 2 & Round 3 \\
\midrule
Share (\%) & 45.6 & 15.4 & 10.3 & 28.7 \\
\bottomrule
\end{tabular*}
\end{table}

\subsection{Sample Budget and Runtime Efficiency}
\begin{table}[!b]
\centering
\caption{Effect of sample budget $N$ and iterations $K$.}
\label{tab:runtime}
\footnotesize
\setlength{\tabcolsep}{2.5pt}
\begin{tabular*}{\columnwidth}{@{\extracolsep{\fill}}lrrrrr@{}}
\toprule
 & & \multicolumn{2}{c}{TransFuser} & \multicolumn{2}{c}{DrivoR} \\
\cmidrule(lr){3-4}\cmidrule(lr){5-6}
Config & Roll. & PDMS $\uparrow$ & ms $\downarrow$ & PDMS $\uparrow$ & ms $\downarrow$ \\
\midrule
\multicolumn{6}{l}{\emph{Effect of samples per round ($K=3$)}} \\
$64 \times 3$ & 192 & 92.11 & 1.81 & 95.12 & 2.30 \\
$128 \times 3$ & 384 & 92.00 & 1.87 & 95.13 & 2.45 \\
$256 \times 3$ & 768 & 92.11 & 1.94 & \textbf{95.27} & 2.66 \\
$512 \times 3$ & 1,536 & 92.03 & 2.23 & 95.15 & 3.29 \\
$1{,}024 \times 3$ & 3,072 & 91.94 & 2.67 & 95.16 & 4.43 \\
\midrule
\multicolumn{6}{l}{\emph{Effect of iterations ($N=256$)}} \\
$256 \times 1$ & 256 & 91.14 & \textbf{1.11} & 95.06 & \textbf{1.63} \\
$256 \times 2$ & 512 & 91.83 & 1.51 & 95.12 & 2.15 \\
$256 \times 4$ & 1,024 & 92.15 & 2.36 & 95.13 & 3.16 \\
$256 \times 5$ & 1,280 & \textbf{92.20} & 2.81 & 95.13 & 3.71 \\
\bottomrule
\end{tabular*}
\end{table}

\emph{Effect of Sample Count and Iterations.}
Table~\ref{tab:runtime} evaluates planning quality across per-round sample counts $N$ and iteration counts $K$ on two contrasting planners: TransFuser (a single-trajectory planner with large room for improvement) and DrivoR (a strong multi-proposal baseline).
At $K=3$, moderate sample budgets already cover the local control neighborhood effectively, with DrivoR peaking at $256\times3$ (95.27) and TransFuser reaching 92.11, whereas further widening $N$ to 512 or 1,024 brings no additional gain.
Varying $K$ at $N=256$ shows that multi-round refinement from $K=1$ to $K=3$ consistently improves both planners, especially for TransFuser, where iterative updates yield higher-scoring trajectories, while performance saturates beyond $K=3$.

\emph{Runtime and GPU Parallelism.}
The latency columns in Table~\ref{tab:runtime} report median search time on an RTX 3090 for the complete replanning loop (sampling, batched scoring, and MPPI updates) using pre-computed and cached visual features.
Because kinematic rollouts are fused in parallel and all candidates in a round are scored in a single GPU batch, latency scales sub-linearly with $N$: expanding the sample pool $16\times$ from 64 to 1,024 adds less than 1\,ms on TransFuser and roughly 2\,ms on DrivoR.
By contrast, optimization rounds execute sequentially, so runtime grows nearly linearly with $K$.

\emph{Operating Point Selection.}
Combining quality and efficiency, $256\times3$ provides a balanced operating point, achieving the highest DrivoR PDMS (95.27) and strong TransFuser performance (92.11) in 1.94--2.66\,ms.
Because visual features are extracted once per frame by the upstream backbone, this millisecond-level replanning loop introduces negligible overhead for real-time deployment.

\section{Conclusion}
This paper presented a training-free, iterative MPPI motion replanning framework for end-to-end autonomous driving that treats a predicted trajectory as a warm start and refines it in continuous vehicle control space using a frozen neural scorer.
By combining temporally correlated, symmetric steering-angle perturbations in a kinematic bicycle model with cross-round candidate selection, GPU-parallel rollouts, and batched scoring, the replanner eliminates curvature-limit violations in accepted revisions while operating in only a few milliseconds per frame.
Across all 12,146 NAVSIM-v1 \texttt{navtest} scenes, it consistently improves all twelve evaluated single-trajectory, generative, and scoring-based planners without retraining, raising DrivoR PDMS to 95.27.

Future work will focus on three directions.
First, incorporating richer evaluation criteria beyond PDMS prediction, such as vehicle dynamics, ride comfort, and multi-agent interaction, into the trajectory scorer can further expand the upper bound of replanning quality.
Second, replacing fixed sampling hyperparameters with scene-adaptive perturbation scales and iteration budgets may improve both efficiency and adaptability across diverse traffic conditions.
Finally, validating the framework on closed-loop, reactive driving benchmarks and real-world vehicle platforms remains an important next step.

\bibliographystyle{IEEEtran}
\bibliography{references}
\end{document}